\documentclass[letterpaper]{article} 
\usepackage[preprint]{aaai2027}
\usepackage[hyphens]{url}  
\usepackage{graphicx} 
\usepackage{natbib}  
\usepackage{caption} 
\usepackage{algorithm}
\usepackage{algorithmic}
\usepackage{booktabs}
\usepackage{multirow}

\usepackage{newfloat}
\usepackage{listings}
\DeclareCaptionStyle{ruled}{labelfont=normalfont,labelsep=colon,strut=off} 
\floatstyle{ruled}
\newfloat{listing}{tb}{lst}{}
\floatname{listing}{Listing}
\title{SIREN: Semantic Index for REcognition of aNything}
\author{Haonan Tong, Zeyu Li, Zheng Pan, Huayu Zhang}
\affiliations{Amap, Alibaba}

\usepackage{amsmath}
\usepackage{amssymb}
\usepackage{amsfonts}
\usepackage{mathtools}

\newcommand{\motivationfigure}{%
  \begin{minipage}{\textwidth}
    \centering
    \includegraphics[width=\textwidth]
    {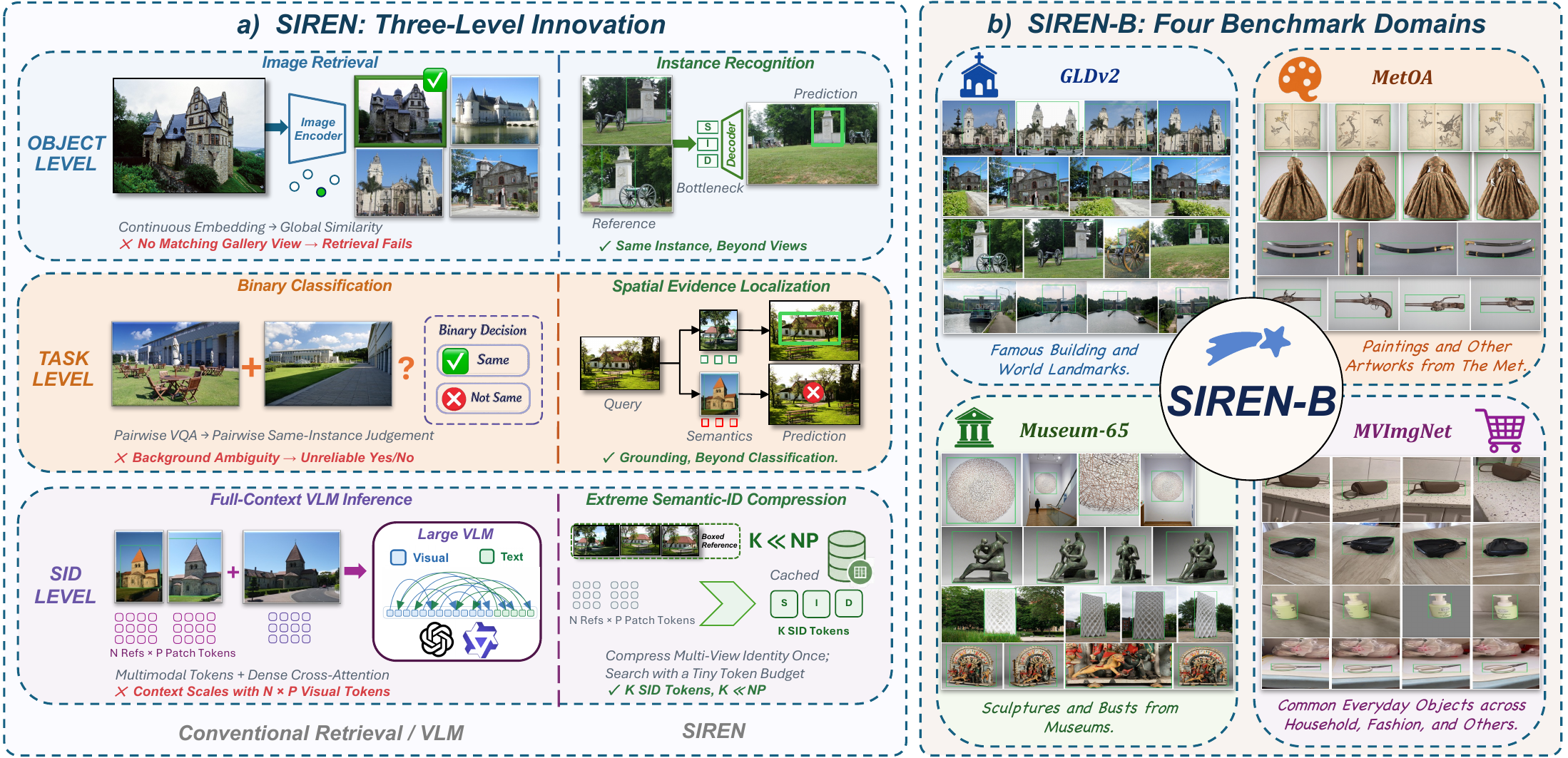}
    
    \captionof{figure}{
    Overview of Semantic Index for REcognition of aNything (SIREN) task and SIREN-B benchmark. 
    SIREN encodes multi-view references into reusable discrete SIDs, 
    enabling instance-level grounding with spatial evidence at a fraction of the token cost of standard VLMs.
    }
    \label{fig:introduction}
  \end{minipage}%
}

\makeatletter
\let\aaai@maketitle\@maketitle
\def\@maketitle{\aaai@maketitle\motivationfigure}
\makeatother

\begin{document}

\maketitle

\begin{abstract}
Semantic world representations must preserve the identity of particular entities across observations, not merely encode their categories. We ask whether the visual evidence needed to find an enrolled instance can be compressed into a few discrete tokens. We introduce \textbf{SIREN} (\textbf{S}emantic \textbf{I}ndex for \textbf{RE}cognition of a\textbf{N}ything), a framework that encodes multiple boxed reference views as an ordered Semantic ID (SID). A reference encoder computes this code once, and a 0.8B grounding decoder reuses it to localize the target or reject it as absent without rereading the references. SIREN learns the interface through straight-through Gumbel--Softmax routing and a conditional-entropy regularizer that discourages different identities from sharing a SID. We introduce SIREN-B, a two-tier benchmark spanning four visual domains with target-present queries and target-absent queries containing fine-grained distractors. We retain the original benchmark comparison for context and report a subsequent archive audit that limits its interpretation: one matching checkpoint archive lists all evaluation signatures among its configured continuation inputs. The historical table describes the original evaluation and query input counts; it does not establish held-out performance or an end-to-end speedup.
\end{abstract}

\begin{figure*}[t]
    \centering
    \includegraphics[width=\textwidth]{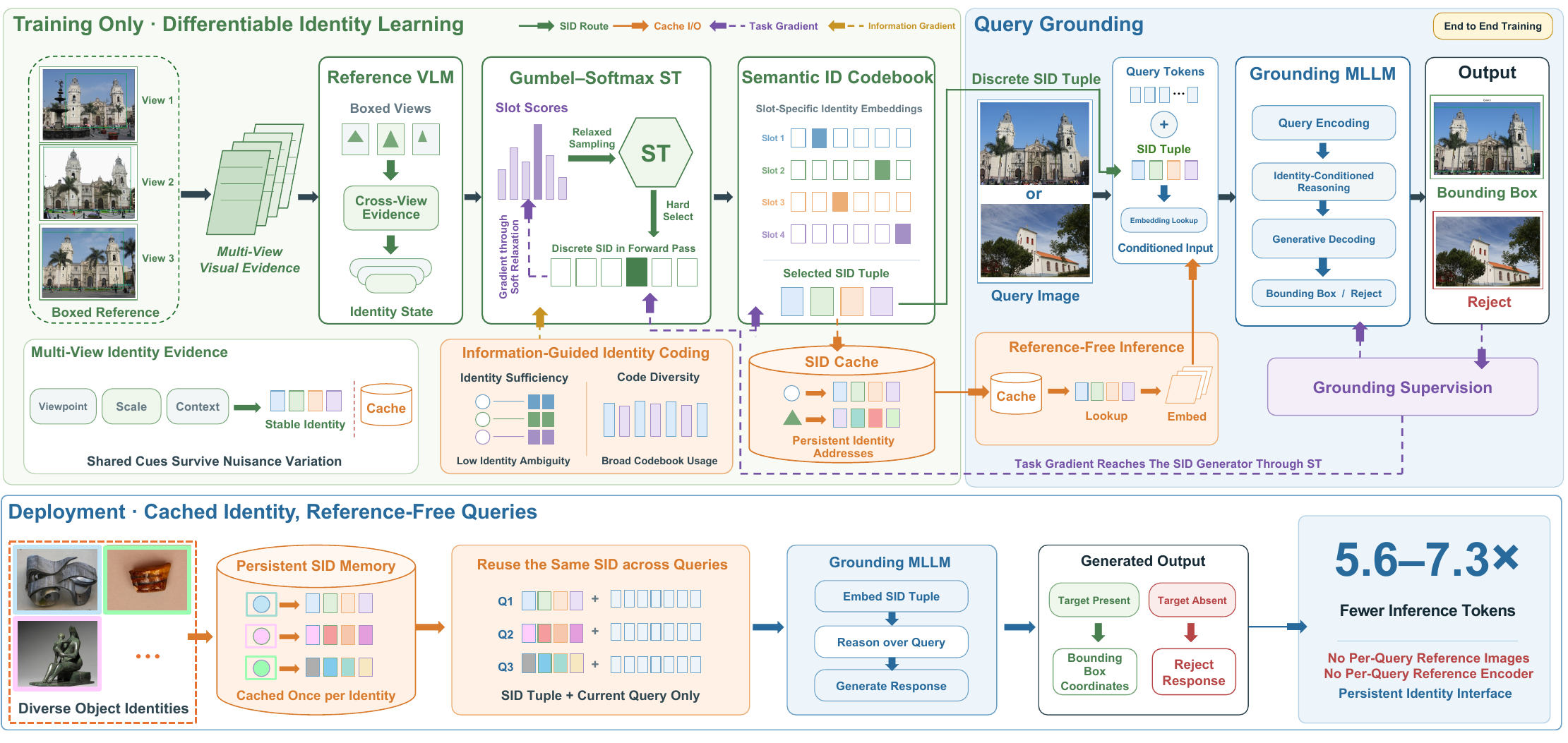}
    \caption{
    Overview. 
    SIREN is trained end-to-end, jointly optimizing the reference encoder, the SID codebooks, and the lightweight grounding decoder via straight-through Gumbel–Softmax routing
    under a grounding loss and a conditional-entropy regularizer that makes the discrete SIDs identity-discriminative.
    }
    \label{fig:siren_pipeline}
\end{figure*}

\section{Introduction}
Humans can often bind a visual object to a compact linguistic description, such as “the red triangle,” and later recognize the same object across changing scenes. This ability reflects a powerful form of visual abstraction: high-dimensional perceptual input can be compressed into discrete semantic symbols that support memory, retrieval, and reasoning. In contrast, despite the tremendous progress of modern vision-language models (VLMs) in broad visual reasoning, their perception remains largely coarse-grained. Existing models exhibit systematic biases ~\cite{lee2025vlindbench,vo2026visionlanguagemodelsbiased,DBLP:conf/icml/VoT0N25} and often miss subtle visual details~\cite{DBLP:conf/eccv/FuHLFWLRSMK24,rahmanzadehgervi2025visionlanguagemodelsblind} that are critical for distinguishing closely similar instances. This gap motivates a central question: \textbf{can VLMs acquire a similar discrete “naming” mechanism for fine-grained visual understanding and efficient reasoning?} Here, “naming” denotes assigning an instance a persistent learned symbol, rather than attaching a human-readable category label or proper name. Drawing inspiration from emergent communication and Lewis signaling games, where agents learn compact messages to refer to visual objects~\cite{DBLP:journals/corr/abs-2006-02419, DBLP:conf/iclr/ChaabouniSATTDM22}, 
we investigate whether discrete symbols can serve as effective abstractions for visual understanding. The key challenge is to make these symbols both abstract enough to capture identity-relevant visual semantics and precise enough to distinguish fine-grained visual instances.

Traditional visual retrieval methods often offer limited flexibility for expressing complex user intent~\cite{Zhang_2024_MagicLens}, 
while Composed Image Retrieval (CIR) methods improve semantic flexibility but still tend to favor high-level semantic matching over instance-level fidelity~\cite{yang2026beyond}.
Beyond retrieval, most large-scale multimodal datasets and benchmarks emphasize general visual reasoning tasks,
such as spatial relations~\cite{DBLP:conf/cvpr/MarsiliAYG25,Tong2024Cambrian1AF},
common knowledge~\cite{DBLP:conf/cvpr/YueNZ0LZSJRSWYY24},
grounding~\cite{DBLP:conf/cvpr/UrbanekBAWSR24}, and mathematical reasoning~\cite{DBLP:conf/eccv/ZhangJZLGQZLCQGL24,wang2024mathvision,DBLP:conf/iclr/LuBX0LH0CG024},
rather than detailed visual discrimination among similar instances. Recent efforts have begun to move toward instance-centric understanding.
TWIN shows that VLMs post-trained on large-scale instance-centric VQA data substantially improve image retrieval performance~\cite{marsili2026same},
while AdaFocal dynamically amplifies cross-attention over user-anchored instance regions through a context-aware modulator, 
improving the balance between instance fidelity and compositional reasoning~\cite{yang2026beyond}. 
However, these advances still leave a fundamental question unanswered: can identity-level visual information be faithfully compressed into one or a few tokens? 
In other words, are token-level representations expressive enough to encode, retrieve, and reason over fine-grained instance knowledge in the real world?

To explore this question, we propose SIREN (Semantic Index for REcognition of aNything), 
a semantic indexing framework that compresses a set of boxed visual references into an ordered, 
discrete Semantic ID (SID) spanning multiple codebook slots. 
The resulting SID serves as the sole identity-conditioning signal for recognizing and localizing the target in query images. 
By decoupling reference-side identity abstraction from query-side recognition and localization, 
SIREN establishes a compact, differentiable identity bottleneck: the references are encoded only once, 
and their identity is subsequently conveyed through the cached SID. 
Learned end-to-end from visual evidence rather than derived from natural language, 
the SID acts as a machine-internal discrete name for the target instance. 
As illustrated in Figure~\ref{fig:introduction}(a), 
SIREN replaces dense reference embeddings or long token contexts with a compact, reusable identity code, allowing reference-side computation to be amortized across query images.
This formulation is particularly valuable in real-world applications, where efficient online inference is essential to a responsive user experience.

To evaluate whether compact token-level representations can support fine-grained identity understanding, we introduce SIREN-B, a benchmark for reference-conditioned instance recognition with localization and rejection. 
As illustrated in Figure~\ref{fig:introduction}(b), SIREN-B spans four visual domains—landmarks, artworks, museum exhibits, 
and everyday objects—with data drawn from GLDv2~\cite{weyand2020google}, MetOA~\cite{metapi,metopenaccess}, 
Museum-65~\cite{balauca2025understanding}, and MVImgNet~\cite{yu2023mvimgnet}, respectively.
The benchmark probes whether a small number of Semantic ID tokens can carry target-specific information across differences in viewpoint, scale, and context. We retain the original comparison as a historical report and qualify its evidence below.
Our contributions are as follows:
\begin{itemize}
    \item We formulate persistent visual identification for semantic world models as localizing a referenced instance in a query image or rejecting it as absent, using a cacheable discrete identity bottleneck that connects offline multi-view identity abstraction with online grounding.
    \item We introduce SIREN, an end-to-end framework that learns factored SIDs via straight-through Gumbel--Softmax routing and a memory-efficient conditional-entropy estimator, producing discrete, identity-discriminative codes without enumerating the SID space.
    \item We introduce SIREN-B, a two-tier, four-domain benchmark, and use its original evaluation to describe the query input budget of the 0.8B decoder and the limits of the available accuracy evidence.
\end{itemize}

\section{Related Work}
\label{sec:related_work}

\paragraph{Semantic and Object-Centric World Representations.}
Open-vocabulary mapping methods associate language-aligned features with
reconstructed geometry or structured scene elements, enabling flexible
text-based access beyond a fixed category vocabulary
\cite{yamazaki2024openfusion,
martins2025ovoslam,katragadda2025onlinelanguagesplatting}.
Object-centric representations maintain instance-level nodes and
relations across observations for association, memory, and planning
\cite{gu2024conceptgraphs,liu2025dynamem,
wang2025octreegraph}. Geo-aware systems further combine maps, point-of-interest
records, trajectories, and street-level imagery for place retrieval and
geographic reasoning
\cite{balsebre2024lamp,feng2025urbanllava,
li2025openmap,danish2025geobench}.
Existing semantic and object-centric world representations organize the semantic, geometric, and relational state of entities. 
However, they have not established whether the visual identity of a particular entity can be compressed into a small set of discrete tokens that remain sufficient, 
as the sole identity-conditioning signal, to re-identify and spatially ground that entity in a new observation. 
SIREN directly investigates this missing token-level abstraction: it compresses multi-view visual evidence into a discrete SID 
and optimizes the SID end to end for instance localization and absence rejection. 
The learned SID can thus serve as a compact interface for carrying entity-specific visual information from world-model memory into online perception.

\paragraph{Visual-Language Modeling.}
Proprietary VLM systems ~\cite{comanici2025gemini,singh2025openai} often achieve leading performance in multimodal understanding, while open-source alternatives ~\cite{marafioti2025smolvlmredefiningsmallefficient, moondream2025moondream2} have become increasingly competitive. 
Despite this progress, VLMs still exhibit systematic biases ~\cite{lee2025vlindbench,vo2026visionlanguagemodelsbiased, DBLP:conf/icml/VoT0N25}, struggle with fine-grained visual perception~\cite{rahmanzadehgervi2025visionlanguagemodelsblind, marsili2026notenhancingvisualperception}, and hallucinate visual details~\cite{DBLP:conf/cvpr/Tong0Z0LX24,wu2024autohallusion,DBLP:conf/eccv/YeBinHCO24}. 
Post-training can specialize VLMs for targeted perceptual and reasoning capabilities~\cite{li2025vocotunleashingvisuallygrounded, muennighoff2025s1simpletesttimescaling, DBLP:conf/iccv/XuJWLSSY25} and align model behavior with human intent~\cite{DBLP:journals/ail/Lee25,yang2025qwen3technicalreport, comanici2025gemini, deepseekai2026deepseekr1incentivizingreasoningcapability, liu2025understandingr1zeroliketrainingcritical, DBLP:conf/nips/FanHYZKZGW25, marsili2025labelsproblemtrainingvisual, DBLP:journals/corr/abs-2605-31096}. 
In recommendation-oriented frameworks such as FORGE~\cite{fu2025forgeformingsemanticidentifiers}, VLMs are further leveraged across multimodal encoding, behavior-aware alignment, and discrete code generation; however, such multi-stage pipelines remain fragmented and susceptible to codebook collapse. 
SIREN instead jointly optimizes the reference-to-SID-to-recognition pathway end to end and directly regularizes the identity discriminability of the resulting codes.

\begin{figure}[t]
\centering
\includegraphics[width=\columnwidth]{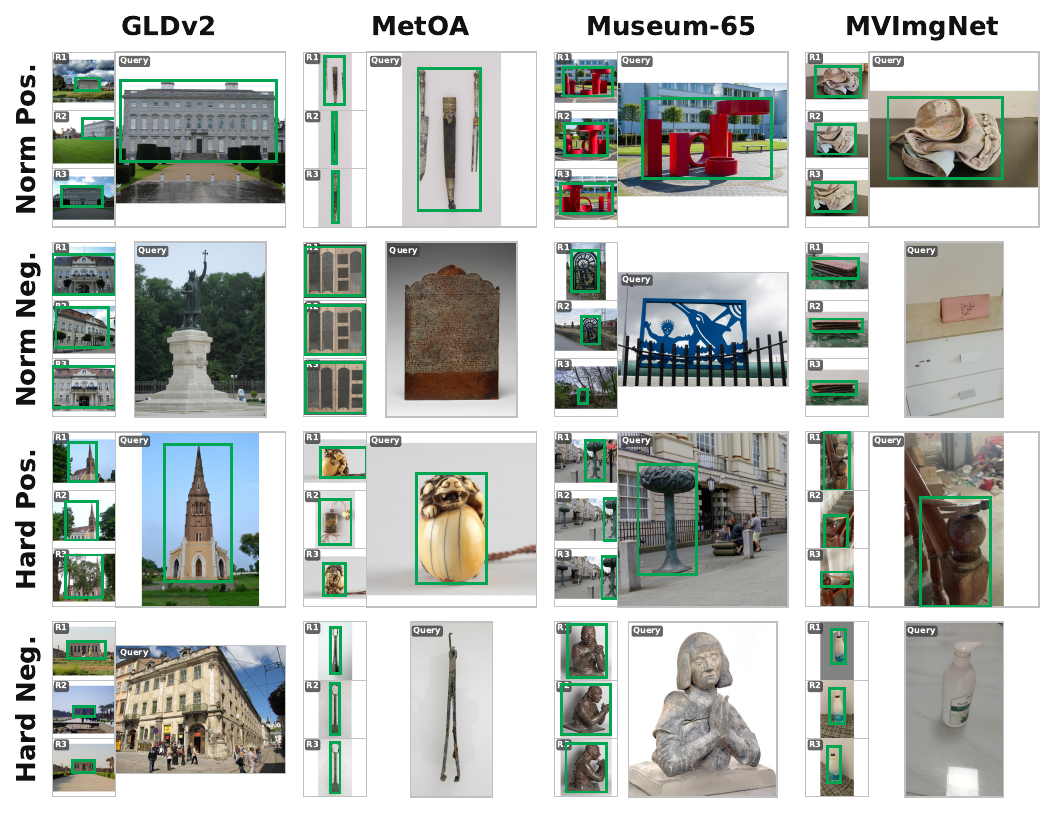}
\caption{Representative examples from SIREN-B.}
\label{fig:siren_b_examples}
\end{figure}

\begin{figure*}[t]
    \centering
    \includegraphics[width=\textwidth]{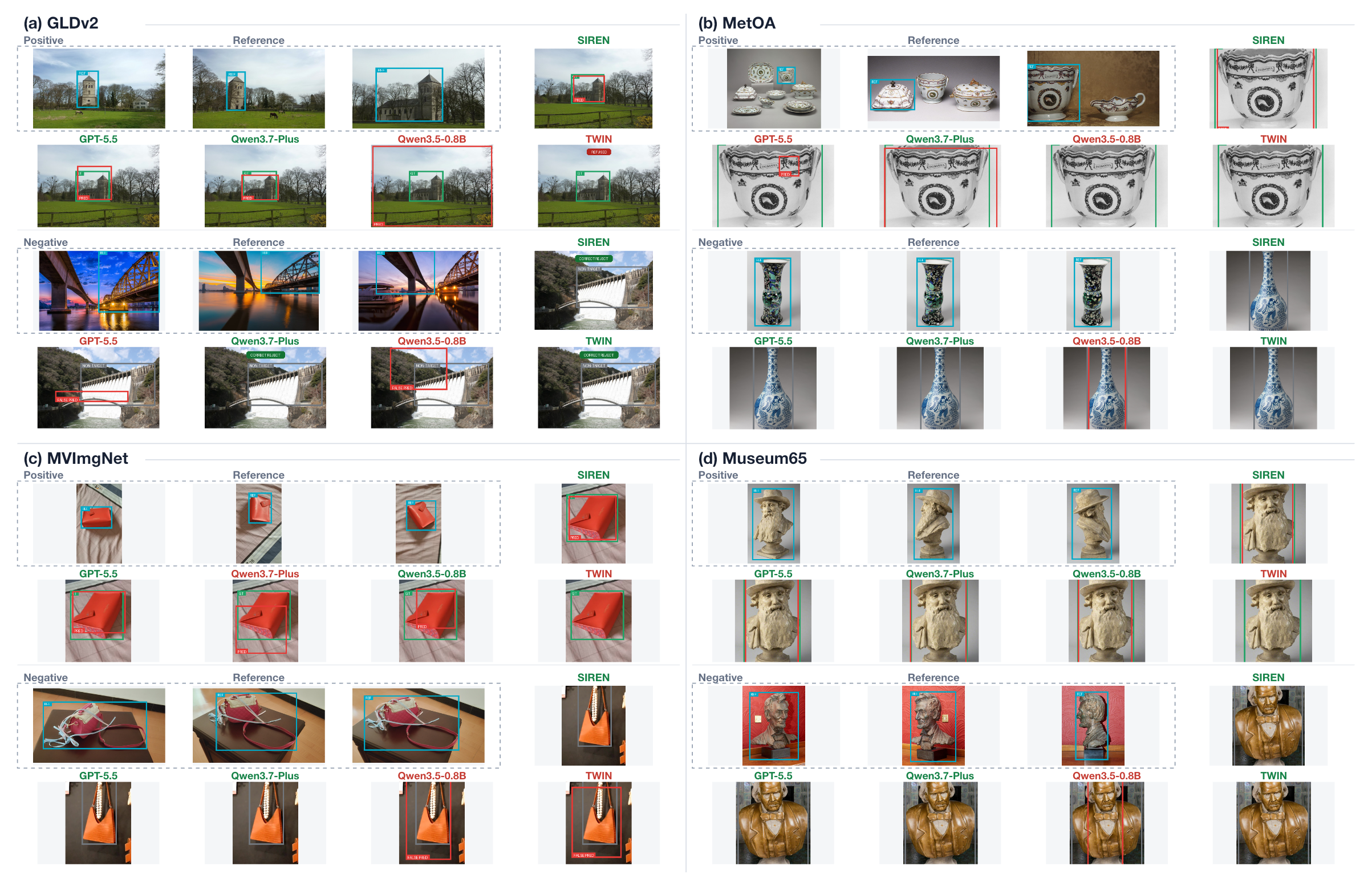}
    \caption{Qualitative results on representative examples from the Hard tier.}
    \label{fig:hard_cases_main}
\end{figure*}

\begin{table}[t]
\caption{Statistics of the SIREN training pool.}
  \vspace{-0.2cm}
\label{tab:train_pool_stats}
\centering
\small
\resizebox{\columnwidth}{!}{
\begin{tabular}{lrrrr}
\toprule
Dataset & Target Inst. & Images & Pos. & Neg. \\
\midrule
GLDv2      & 8,473  & 33,892  & 8,473  & 16,932 \\
MetOA      & 22,642 & 90,568  & 22,642 & 45,260 \\
Museum-65  & 11,307 & 45,002  & 11,307 & 22,556 \\
MVImgNet   & 7,800  & 31,200  & 7,800  & 15,588 \\
\midrule
\textbf{Total}
& \textbf{50,222}
& \textbf{200,662}
& \textbf{50,222}
& \textbf{100,336} \\
\bottomrule
\end{tabular}
}
  \vspace{-0.3cm}
\end{table}

 \begin{table*}[t] 
 \caption{Historical comparison on the Norm and Hard tiers of SIREN-B, as originally reported. Precision (Prec.), recall (Rec.), and F1 are reproduced for context. This table is not an independent held-out comparison; see the archive audit in Experiments.}
  \vspace{-0.2cm}
  \label{tab:main_results}
  \centering
  \small    
  \setlength{\tabcolsep}{3pt}
  \newcommand{\tk}[2]{#1{\scriptsize$\pm$#2}}

  \resizebox{\textwidth}{!}{%
  \begin{tabular}{l|cccc|cccc|cccc}
  \toprule
  \multirow{2}{*}{Method}
  & \multicolumn{4}{c|}{Norm}
  & \multicolumn{4}{c|}{Hard}
  & \multicolumn{4}{c}{Avg.} \\
  \cmidrule(lr){2-5}
  \cmidrule(lr){6-9}
  \cmidrule(lr){10-13}
  & Prec. & Rec. & F1 & Input Tokens
  & Prec. & Rec. & F1 & Input Tokens
  & Prec. & Rec. & F1 & Input Tokens \\
  \midrule
  GPT-5.5
  & 96.9 & \textcolor{green!50!black}{\textbf{94.0}} & \textcolor{green!50!black}{\textbf{95.4}} & \tk{3816.7}{1086.5}
  & 74.8 & 82.2 & \textcolor{green!50!black}{\textbf{78.3}} & \textcolor{red!75!black}{\tk{4000.1}{982.3}}
  & 85.8 & 88.1 & \textcolor{green!50!black}{\textbf{86.9}} & \textcolor{red!75!black}{3908.4} \\
  GPT-5.2
  & 86.9 & 53.0 & 65.8 & \textcolor{red!75!black}{\tk{3818.0}{1086.2}}
  & 22.1 & 20.9 & 21.5 & \tk{3997.0}{980.1}
  & 54.5 & 37.0 & 43.7 & 3907.5 \\
  GPT-5.1
  & 51.7 & 60.0 & 55.6 & \tk{3267.8}{599.6}
  & 12.7 & 44.0 & 19.7 & \tk{3344.0}{582.7}
  & 32.2 & 52.0 & 37.7 & 3305.9 \\
  Qwen3.7
  & \textcolor{green!50!black}{\textbf{99.5}} & 91.5 & 95.3 & \tk{3462.6}{934.6}
  & \textcolor{green!50!black}{\textbf{75.1}} & 75.9 & 75.5 & \tk{3673.6}{837.6}
  & \textcolor{green!50!black}{\textbf{87.3}} & 83.7 & 85.4 & 3568.1 \\
  Qwen3.5-27B
  & 86.4 & 93.8 & 89.9 & \tk{3400.5}{900.1}
  & 30.6 & \textcolor{green!50!black}{\textbf{86.9}} & 45.2 & \tk{3601.8}{709.5}
  & 58.5 & \textcolor{green!50!black}{\textbf{90.3}} & 67.6 & 3501.2 \\
  Qwen3.5-0.8B
  & \textcolor{red!75!black}{\textbf{37.9}} & 58.0 & 45.9 & \tk{3400.5}{900.1}
  & \textcolor{red!75!black}{\textbf{11.8}} & 49.7 & \textcolor{red!75!black}{\textbf{19.1}} & \tk{3601.8}{709.5}
  & \textcolor{red!75!black}{\textbf{24.9}} & 53.9 & 32.5 & 3501.2 \\
  \midrule
  TWIN-1B (bbox)
  & \textcolor{red!75!black}{\textbf{49.4}} & \textcolor{red!75!black}{\textbf{60.8}} & \textcolor{red!75!black}{\textbf{54.5}} & \tk{3005.9}{300.3}
  & \textcolor{red!75!black}{\textbf{16.3}} & \textcolor{red!75!black}{\textbf{50.8}} & \textcolor{red!75!black}{\textbf{24.7}} & \tk{3050.6}{284.4}
  & \textcolor{red!75!black}{\textbf{32.8}} & \textcolor{red!75!black}{\textbf{55.8}} & \textcolor{red!75!black}{\textbf{39.6}} & 3028.3 \\
  TWIN-1B (same/diff)
  & 66.8 & 96.8 & 79.1 & \textcolor{green!50!black}{\tk{2972.9}{300.3}}
  & 37.3 & 97.9 & 54.1 & \textcolor{green!50!black}{\tk{3017.6}{284.4}}
  & 52.1 & 97.3 & 66.6 & \textcolor{green!50!black}{2995.3} \\
  \midrule
  \textbf{SIREN (Ours)}
  & \textbf{\tk{98.1}{0.7}} & \textbf{\tk{79.3}{2.0}} & \textbf{\tk{87.7}{1.6}} & \textbf{\tk{528.5}{64.1}}
  & \textbf{\tk{82.7}{2.6}} & \textbf{\tk{77.5}{3.0}} & \textbf{\tk{80.0}{2.4}} & \textbf{\tk{537.8}{59.9}}
  & \textbf{90.4} & \textbf{78.4} & \textbf{83.9} & \textbf{533.2} \\
  \bottomrule
  \end{tabular}}
  \vspace{-0.3cm}
  \end{table*}

\section{Method}
\label{sec:method}
Figure~\ref{fig:siren_pipeline} illustrates the SIREN architecture, where a reference VLM encodes multi-view references into a discrete Semantic ID, and a grounding VLM decodes it within a query image context to predict a bounding box or rejection response.

\subsection{Problem Formulation}
Let \(U\) denote the target entity, and let \(X\) be a set of reference images
in which \(U\) is marked by bounding boxes. Given a query image \(I^q\), the
target response \(Y\) is the ground-truth box of \(U\) when the entity is
present and a rejection response otherwise.

The reference encoder, parameterized by \(\phi\), maps \(X\) to an ordered
\(S\)-slot SID
\[
T=(t_1,\ldots,t_S)\in[V]^S,
\qquad [V]=\{1,\ldots,V\},
\]
where \(t_s\) is the code index at slot \(s\), \(S\) is the number of slots,
and \(V\) is the number of codes per slot. We denote the encoder-induced
distribution by \(q_{\phi}(T\mid X)\). The grounding decoder, parameterized by
\(\theta\), models \(p_{\theta}(Y\mid T,I^q)\). We formulate SID
learning as
\begin{equation}
\begin{aligned}
\max_{\phi}\quad
&I(Y;T\mid I^q)\\
\mathrm{s.t.}\quad
&H(U\mid T)\leq\epsilon,\\
&T\sim q_{\phi}(\cdot\mid X).
\end{aligned}
\label{eq:information-problem}
\end{equation}
\noindent The conditional mutual information \(I(Y;T\mid I^q)\) measures how
informative the SID is about the required output once the query is known. The entropy \(H(U\mid T)\)
measures how uncertain the identity remains after observing an SID. This
constraint is directional rather than symmetric: it discourages one SID from
being shared by multiple identities, but does not constrain \(H(T\mid U)\).
Consequently, different reference sets for the same identity may produce different
SIDs without penalty.

\paragraph{Entropy-Regularized Training Objective.}
Let \(\mathcal D\) denote the
empirical training distribution over \((U,X,I^q,Y)\).
We use the decoder negative log-likelihood as a variational upper bound on the conditional entropy and relax the constraint into the training loss
\begin{equation}
\begin{aligned}
\mathcal L(\phi,\theta)
={}&
\mathbb E_{\substack{(U,X,I^q,Y)\sim\mathcal D\\
T\sim q_{\phi}(\cdot\mid X)}}
\!\left[
-\log p_{\theta}\!\left(
Y\mid T,I^q
\right)
\right]\\
&+\lambda_{\mathrm{info}}\,
\mathcal L_{\mathrm{info}}.
\end{aligned}
\label{eq:practical-objective}
\end{equation}
Here, \(\lambda_{\mathrm{info}}\geq0\) is the Lagrange multiplier. The first
term trains bounding-box generation and rejection, while the second is the
information regularizer
\(\mathcal L_{\mathrm{info}}=H(U\mid T)\).

\subsection{Differentiable Semantic ID Generation}

To parameterize \(q_{\phi}(T\mid X)\), the reference encoder
\(f_{\phi}\) outputs one \(V\)-way logit vector per slot:
\[
(\ell_1,\ldots,\ell_S)=f_{\phi}(X),
\qquad \ell_s\in\mathbb R^V.
\]
The component \(\ell_{s,v}\) scores code \(v\in[V]\) at slot \(s\).
During training, each choice is relaxed with
Gumbel--Softmax~\cite{maddison2016concrete,jang2016categorical}:
\[
\mathbf z_s
=
\operatorname{softmax}\!\left(
\frac{\ell_s+\mathbf g_s}{\tau}
\right).
\]
Here, \(\mathbf z_s=(z_s(1),\ldots,z_s(V))\) is the relaxed assignment,
\(\tau>0\) is the temperature, and the components of \(\mathbf g_s\) satisfy
\(g_{s,v}\stackrel{\mathrm{i.i.d.}}{\sim}\mathrm{Gumbel}(0,1)\).
Independent slot samples induce \(q_{\phi}(T\mid X)\). The hard index and its
one-hot vector are related explicitly by
\[
t_s=\arg\max_{v\in[V]}z_s(v),
\qquad
h_s(v)=\mathbb I[v=t_s],\quad v\in[V],
\]
where \(\mathbb I[\cdot]\) is the indicator function. The straight-through
assignment is
\[
\widetilde{\mathbf h}_s
=
\operatorname{sg}(\mathbf h_s-\mathbf z_s)+\mathbf z_s,
\]
where \(\operatorname{sg}\) is the stop-gradient operator. Its forward value is
\(\mathbf h_s\), while its gradient follows \(\mathbf z_s\). At inference,
Gumbel noise is removed and \(t_s=\arg\max_{v\in[V]}\ell_{s,v}\).

\paragraph{Decoder-side SID Codebook.}
Each slot has a learned codebook, separate from the decoder's word-token
embeddings. The straight-through assignment selects one code vector for the
corresponding SID position in the decoder input. The slot-specific codebooks
are trained jointly with the reference encoder and grounding decoder.

\subsection{Memory-Efficient Estimator}

To estimate the information regularizer without large mini-batches, we
maintain a fixed-size rolling window of recent identity--SID assignments. Only
observed assignments are stored, and gradients are retained only for the
current mini-batch. This avoids constructing the full SID space and reduces GPU memory usage.

\subsection{Persistent SIDs for Efficient Grounding}
\paragraph{Cached Inference.}
Each identity is encoded once offline and its SID is cached. Subsequent queries
invoke only the grounding decoder, requiring no human-provided name or
description and no repeated reference encoding. New identities can be enrolled
by caching their SIDs without retraining.

\paragraph{SID Purity.}
SID purity measures how consistently each SID corresponds to a single identity
in the evaluation set. It is computed by identifying the most common identity
for each SID and averaging the results based on SID frequency. A higher score
indicates fewer SIDs shared across different identities.

\subsection{Benchmarking}
\label{sec:benchmark}

\paragraph{Data Sources.}
We construct SIREN-B (Figure~\ref{fig:siren_b_examples}) from four
public data sources: \textbf{GLDv2}~\cite{weyand2020google} for landmarks,
\textbf{MetOA} (The Met Open Access)~\cite{metopenaccess,metapi} for artworks,
\textbf{Museum-65}~\cite{balauca2025understanding} for museum exhibits, and
\textbf{MVImgNet}~\cite{yu2023mvimgnet} for multi-view everyday objects.

\paragraph{Annotation.}
Candidate boxes are initialized from source annotations, metadata-derived regions, or localization inferred using an in-house Qwen3-VL-Plus model. Five domain experts verify each candidate for (i) identity consistency across the three references, (ii) target presence/absence in the query, (iii) bounding box correctness and tightness, and (iv) unambiguous target identity.

\paragraph{Quality Control.}
Incorrect boxes are manually corrected. Samples are discarded if the target identity is unreliable, image quality is insufficient, the target is severely occluded, or the target and distractor are visually indistinguishable. Ambiguous cases are re-examined, and unresolved samples are removed.

\paragraph{Hard Tier.}
The Hard tier uses the union of errors from four reference-consuming models (GPT-5.1, GPT-5.2, GPT-5.5, and Qwen3-VL) rather than a single selector. The Hard tier contains 191 target-present queries and 723 target-absent queries. For negatives, visually similar but distinct identities are paired within each source dataset to produce target-absent queries with fine-grained distractors. Results on this tier describe the selected cases, not an unselected input distribution.

\paragraph{Norm Tier.}
The Norm tier excludes all Hard-tier identities. We randomly sample 100 positive and 100 negative examples from each of the four source datasets (GLDv2, MetOA, Museum-65, MVImgNet), yielding 800 samples.

\paragraph{Training Set.}
The training-pool design uses the same four datasets and excludes evaluation identities and negative pairs by construction. Its reported inventory is 50,222 target instances, 200,662 images, 50,222 positive samples, and 100,336 negative samples (Table~\ref{tab:train_pool_stats}). This inventory does not certify the inputs configured for every checkpoint; see the archive audit in Experiments.

\section{Experiments}
\paragraph{Model Configuration and Metrics.}
We instantiate the reference encoder with Qwen3.5-4B and the grounding decoder with Qwen3.5-0.8B, using $S=4$ SID slots with $V=512$ codes each. This asymmetric design computes the SID once for caching and uses the smaller decoder for online grounding. We distinguish refusal-only recognition from joint localization and rejection: the joint score requires a valid box with IoU $\geq 0.5$ on a target-present query and an explicit refusal on a target-absent query. The original table was described as aggregating three complete runs; the available archive does not authenticate that aggregation or its reported standard deviations.

\paragraph{Baselines.} 
We compare SIREN against representative proprietary and open-weight VLMs under a zero-shot reference-query evaluation protocol. Proprietary baselines include GPT-5.1, GPT-5.2, GPT-5.5~\cite{singh2025openai}, and Qwen3.7~\cite{qwen3vl}, all queried in non-thinking mode for efficiency. Open-weight baselines comprise two TWIN-1B~\cite{marsili2026same} variants (bounding-box output vs.\ identity decision), plus Qwen3.5-0.8B and Qwen3.5-27B~\cite{qwen35} deployed locally.

\paragraph{Main.} 
Table~\ref{tab:main_results} reproduces the original SIREN-B comparison for context; Fig.~\ref{fig:hard_cases_main} shows selected examples. The original SIREN row reports \(90.4\%\) precision, \(78.4\%\) recall, and \(83.9\%\) F1 averaged across the two tiers. These entries, including their reported variation, are historical aggregates rather than independently verified estimates.

\FloatBarrier
\section{Conclusion}

We presented SIREN, which encodes multi-view visual references as discrete SIDs and reuses them for grounding and rejection without re-encoding the references. The design separates reference enrollment from query inference, but the available historical comparison does not establish held-out accuracy or deployment speed. An independent evaluation with matched cached controls is needed to characterize the storage--accuracy trade-off. Encoding query images into SIDs and scoring several enrolled instances in a single pass remain directions for future work.

\bibliography{aaai2027}

\end{document}